\documentclass[10pt,twocolumn,letterpaper]{article}

\usepackage[pagenumbers]{cvpr}
\usepackage{tabularx}
\usepackage{booktabs}
\usepackage[table]{xcolor}
\usepackage{multirow}
\definecolor{gainblue}{HTML}{2878B5}
\definecolor{fredbg}{HTML}{D6E8F5}
\newcommand{\gain}[1]{%
  \textcolor{gainblue}{\tiny(#1)}%
}
\newcommand{\smallnote}[1]{%
  {\tiny(#1)}%
}

\usepackage{microtype}

\definecolor{cvprblue}{rgb}{0.21,0.49,0.74}
\usepackage[breaklinks,colorlinks,allcolors=cvprblue]{hyperref}

\def\confName{CVPR}
\def\confYear{2027}

\title{FRED: Refining Coarse Features for Dense Feature Upsampling \\without Dense Feature Targets}

\author{Xiaoqiong Liu$^{1}$ \;\;\; Weishi Shi$^{1}$ \;\;\; Heng Fan$^{1}$\\
$^{1}$Department of Computer Science and Engineering, University of North Texas\\
{\tt\small xiaoqiongliu@my.unt.edu; weishi.shi@unt.edu; heng.fan@unt.edu}}
\begin{document}

\maketitle

\begin{abstract}
Feature upsampling converts coarse vision foundation model (VFM) features into dense representations for pixel-level tasks, yet two challenges remain. First, pixel-level VFM features are not directly observed. Methods that construct dense pseudo-targets from coarse features can provide useful spatial guidance, but regressing these targets may suppress fine-scale variation that is absent from the supervision. Second, image-guided upsamplers often form dense features largely through spatial mixing of coarse tokens, leaving limited opportunity to adapt the source representation before densification. To address these issues, we introduce \emph{\textbf{FRED}}, a feature upsampling framework that combines a lightweight local token refiner with supervision tailored to partial observations. Specifically, the refiner first adapts the coarse representation before upsampling, while supervision follows a simple principle of preserving feature values where they are observed and supervising properties and relations where they are not. Extensive experiments across backbones and upsampling architectures show that, FRED consistently improves fine-grained boundary-sensitive representation and downstream video propagation performance, with gains of up to $10.89$ points in boundary mIoU and $8.75$ J\&F on DAVIS. These results demonstrate the effectiveness of jointly refining coarse representations and exploiting partial observations to guide high-quality feature upsampling. Code will be released.
\end{abstract}

\section{Introduction}
\label{sec:intro}

Vision foundation models (VFMs) have become general-purpose feature extractors for a wide range of visual tasks. Models such as DINO~\cite{oquab2023dinov2,simeoni2025dinov3}, CLIP~\cite{radford2021learning}, and SigLIP~\cite{tschannen2025siglip} learn highly transferable representations, but their features are typically produced at coarse spatial resolutions. For instance, a typical ViT processing a $518\times518$ image produces only a $37\times37$ grid of patch tokens, whereas pixel-level tasks such as semantic segmentation ~\cite{long2015fully}, video object segmentation~\cite{ravi2025sam}, correspondence~\cite{oquab2023dinov2}, and point tracking~\cite{tumanyan2024dino} require much finer spatial representations. Task-agnostic feature upsampling aims to bridge this gap by transforming coarse VFM features into dense representations without retraining the underlying foundation models.

Two key challenges arise when learning such dense representations. The first is the lack of reliable dense feature supervision. Although evaluating VFM backbones at higher resolutions can provide finer feature observations, it becomes computationally expensive as the number of tokens increases, particularly when approaching pixel-level resolution. One approach is to construct dense pseudo-targets from coarse features. For example, LoftUp~\cite{huang2025loftuplearningcoordinatebasedfeature} interpolates coarse features and refines their spatial structure using masks from SAM~\cite{kirillov2023segment}. While such targets provide useful spatial guidance, they are constructed from coarse observations rather than directly observed dense VFM features, leaving fine-scale variations insufficiently represented. When used as fixed regression targets, they may therefore suppress meaningful local feature variations that are absent from the supervision. Our experiments confirm this limitation, showing that dense feature regression substantially reduces local feature variation and degrades DAVIS label propagation, where $k$-NN matching relies on pairwise feature relationships.

\begin{figure*}[t]
    \centering
    \includegraphics[width=\textwidth]{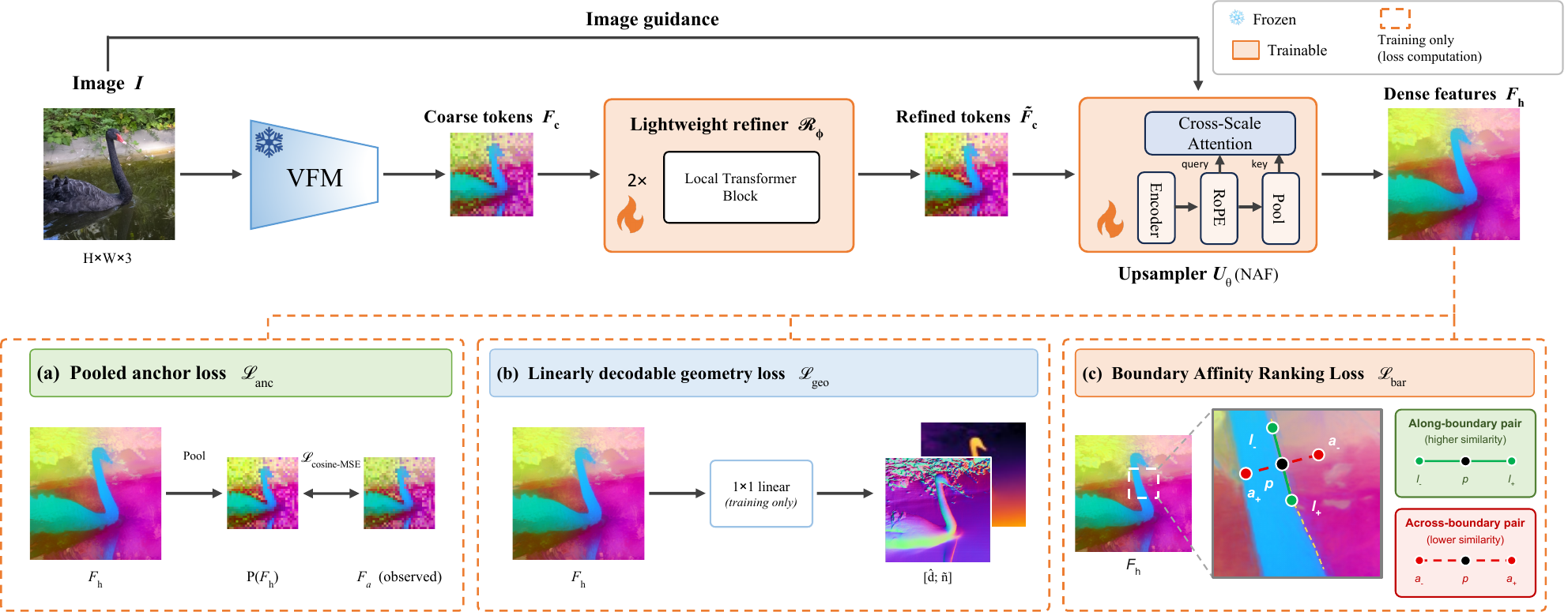}
    \caption{
    Overview of FRED. A frozen vision foundation model extracts source tokens $F_c$ from a downsampled image and full-resolution anchor features $F_a$ for training. A lightweight local refiner adapts $F_c$ before image-guided upsampling produces dense features $F_h$. Pooled consistency preserves the observed anchor features, while a training-only depth-and-normal readout and boundary affinity ranking (BAR) constrain unresolved fine-scale structure. All geometry-specific components are removed at inference.
    }
    \label{fig:overview}
\end{figure*}

The second difficulty lies in the representation being upsampled. Image-guided upsamplers can use high-resolution image structure to spatialize coarse features, but filtering- and cross-attention-based designs still form dense outputs largely by mixing information already present in the source tokens. In NAF~\cite{chambon2025nafzeroshotfeatureupsampling}, for example, image features determine spatial propagation weights while VFM tokens provide the values being mixed. If these source tokens are noisy or spatially ambiguous, the dense output may inherit these limitations even when their spatial placement is improved. Training the upsampler on the target backbone can better adapt the propagation rule to that feature space and preserve region-level semantics, but it does not necessarily resolve ambiguities already present in the source representation. This limitation becomes particularly evident in boundary-sensitive tasks and video label propagation, where fine-grained spatial information is crucial. The latter directly relies on local feature similarity, making it sensitive to spatial ambiguity and correspondence errors.

We address these two challenges with \textbf{FRED}, a feature upsampling framework that combines a lightweight local token refiner with supervision designed for partially observed dense features. The refiner first adapts neighboring source tokens before image-guided upsampling. The supervision then preserves observed feature values while constraining the properties and relationships of unobserved dense features. Specifically, pooled feature consistency anchors the dense prediction to full-resolution VFM observations at the anchor grid. At finer spatial locations, where the exact VFM feature vector is unknown, a training-only linear readout for depth and surface normals constrains local geometric properties, while our boundary affinity ranking (BAR) objective constrains relative feature similarity across geometric discontinuities. In this way, FRED supervises fine-scale structure without requiring explicit pixel-level VFM feature targets.

In FRED, the two components, the refiner and the supervision strategy, play complementary roles. The refiner improves the source representation, while the supervision guides this refinement without relying on constructed pixel-level feature targets. Across different VFM backbones and upsampling architectures, FRED consistently improves boundary-sensitive representation quality and video propagation performance. In particular, on SigLIP-B, applying FRED to UPLiFT improves boundary mIoU by $10.89$ points and DAVIS J\&F by $8.75$ points, while maintaining strong semantic segmentation performance. FRED further improves diverse upsampling architectures, including NAF, AnyUp, and UPLiFT, across different backbone families without modifying their underlying upsampling operators, demonstrating broad compatibility with existing feature upsampling methods.

In summary, our main contributions are three-fold:
\begin{itemize}
\item \textbf{Supervision under partial observation without dense pseudo-targets.}
We distinguish VFM feature values observed at the full-resolution anchor grid from finer-scale structure that remains unobserved. FRED preserves the observed values through pooled consistency, while constraining the unresolved fine scale through geometry-derived properties and relations rather than assigning pixel-level feature vectors. This avoids the oversmoothing and loss of sub-token variation induced by dense interpolated regression.

\item \textbf{A lightweight token refinement component.}
For filtering-based upsamplers such as NAF, image guidance determines how
source features are spatially mixed. FRED complements this process with a
local refiner on the source token grid, allowing neighboring source tokens to
adapt before upsampling. This separates adaptation of the representation
being propagated from its subsequent spatial densification.

\item \textbf{Cross-backbone and cross-architecture validation.} We show consistent improvements across spatially strong and weak VFM representations and across multiple upsampling architectures, with the largest gains on boundary-sensitive and feature-propagation readouts where fine-scale spatial organization matters most.
\end{itemize}

\section{Related Work}
\label{sec:related_work}

\paragraph{Feature upsampling for vision foundation models.} Task-agnostic feature upsampling densifies pretrained VFM representations without task-specific decoders. Early methods leverage additional backbone observations for supervision: FeatUp~\citep{fu2024featup} uses multi-view consistency, LiFT~\citep{suri2024lift} learns from higher-resolution backbone features, and FeatSharp~\citep{Ranzinger2025FeatSharpYV} combines tiled features with local refinement. JAFAR~\citep{couairon2025jafar} employs attention-based upsampling, while LoftUp~\citep{huang2025loftuplearningcoordinatebasedfeature} constructs mask-guided pseudo-targets with self-distillation. More recent methods emphasize efficiency and generality. AnyUp~\citep{wimmer2026anyup} enables cross-backbone transfer, NAF~\citep{chambon2025nafzeroshotfeatureupsampling} performs zero-shot upsampling using image-derived attention weights, and UPLiFT~\citep{walmer2026uplift} introduces an efficient Local Attender for iterative densification. Upsample Anything~\citep{seo2025upsample} learns image-dependent upsampling kernels, while RaysUp~\citep{raysup_eccv2026} incorporates ray-based geometric priors. Other recent approaches explore alternative sources of fine-scale information, including intermediate ViT features in ViT-Up~\citep{wandel2026vitup} and spatially weighted inverse reconstruction in Weighted Reverse Convolution~\citep{li2026wrc}.

The above methods differ in their architectures and applicability, but generally rely on additional backbone evaluations, multi-view consistency, constructed feature targets, or image reconstruction for supervision. In contrast, FRED addresses a complementary question of how to supervise dense features when pixel-level VFM feature observations are unavailable. Specifically, FRED preserves directly observed feature values while imposing structural constraints on unobserved fine-scale representations, without requiring constructed dense feature targets.

\vspace{0.5em}
\noindent
\textbf{Structural guidance for dense representations.}
Geometric and relational cues have also been used to improve dense visual representations. LILA~\citep{araslanov2026lila} learns pixel-level descriptors from video using depth and motion cues produced by off-the-shelf models, encouraging geometric information to remain linearly accessible from the representation. RaysUp~\citep{raysup_eccv2026} instead introduces geometry through ray-based positional and neighborhood priors inside the upsampling architecture. Related work outside feature upsampling also supports separating semantic assignment from spatial structure; for example, ModuSeg~\citep{he2026moduseg} combines semantic foundation-model features with class-agnostic geometric proposals rather than jointly optimizing both roles.

FRED differs in how these signals are used to supervise feature densification. Rather than constructing a dense feature target, we separate supervision according to what is actually observed. Full-resolution VFM observations constrain feature values at the anchor grid, while geometric cues constrain the otherwise unobserved fine-scale structure through complementary low-dimensional and relational objectives. A linear readout encourages depth and normals to remain accessible from the dense representation, and boundary affinity ranking constrains relative feature similarity across geometric discontinuities. Thus, geometry restricts the organization of the dense feature field without prescribing its feature vectors. All geometry-specific supervision is used only during training.

\section{Method}
\label{sec:method}
\begin{figure}[t]
    \centering
    \includegraphics[width=\linewidth]{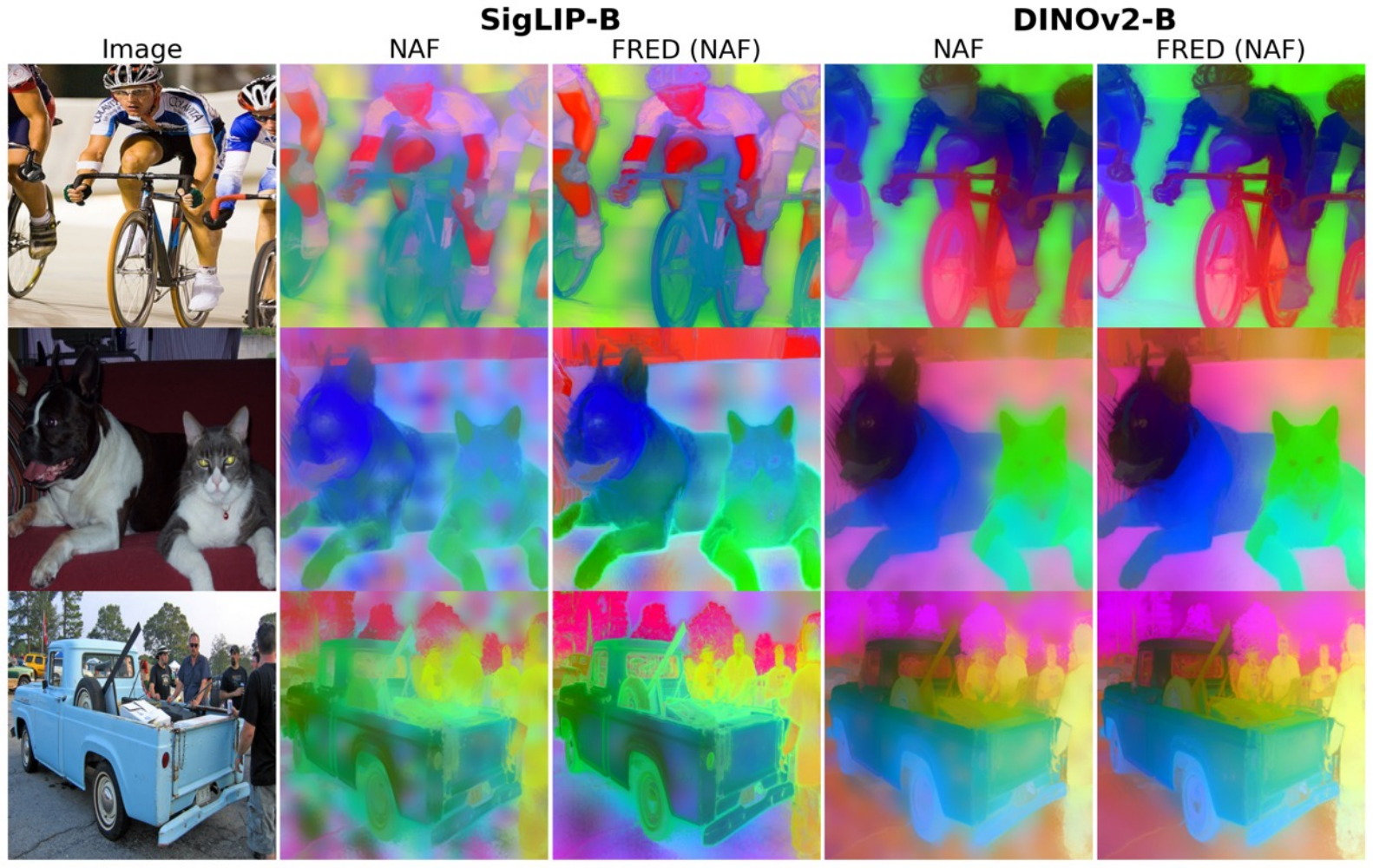}
    \caption{
    \textbf{PCA visualization of upsampled features.} We compare NAF and NAF trained with the proposed FRED on SigLIP-B and DINOv2-B.
    }
    \label{fig:pca_vis}
    \vspace{-2mm}
\end{figure}

\begin{figure*}[t]
    \centering
    \includegraphics[width=\textwidth]{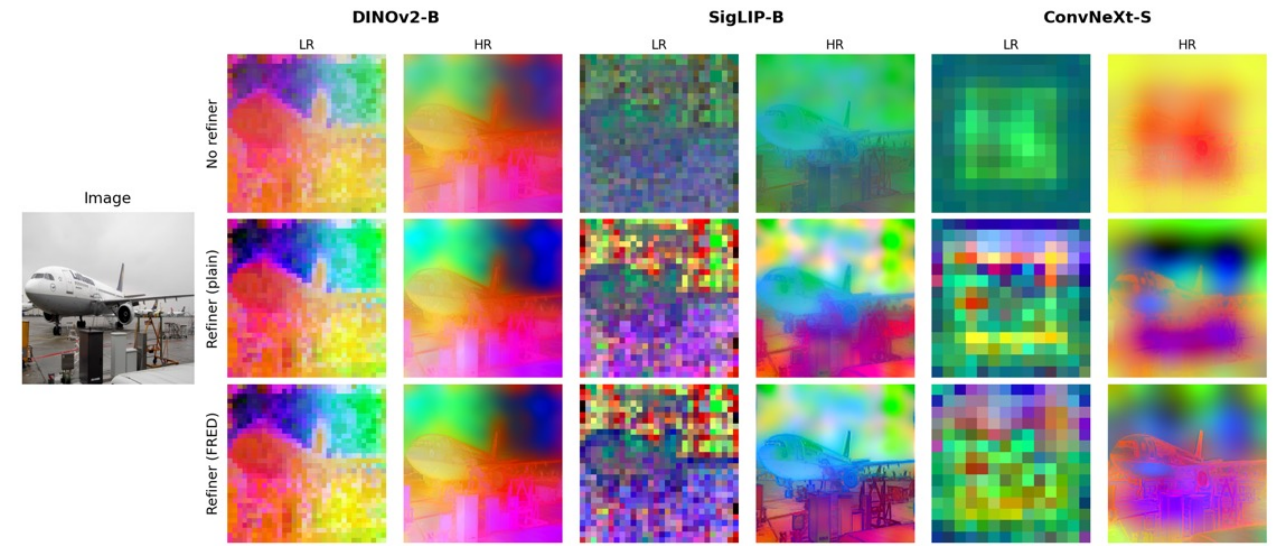}
    \caption{
    \textbf{Effect of token refinement across backbones.}
    PCA visualizations of the coarse (LR) and upsampled (HR) features
    without a refiner, with a refiner trained under the plain objective,
    and with a refiner trained under FRED.
    }
    \label{fig:refiner_pca}
\end{figure*}

\subsection{Overview}
\label{sec:method_overview}

Given an input image $I$, a frozen vision foundation model $E$ extracts
source tokens $F_{c}\in\mathbb{R}^{C\times h_c\times w_c}$ from a
downsampled image $I_{\mathrm{low}}$. During training, we additionally
extract anchor features
$F_a\in\mathbb{R}^{C\times h_a\times w_a}$ from the full-resolution image.
Our goal is to predict a dense feature field
$F_h\in\mathbb{R}^{C\times G\times G}$, where $G$ is substantially larger
than the anchor-grid resolution. Figure~\ref{fig:overview} shows the
training pipeline. FRED designs its supervision according to where VFM
feature values are observed. At the anchor grid, $F_a$ provides direct
feature-value supervision through pooled feature consistency. At finer
spatial scales, the exact VFM feature vectors are unavailable. Rather than
constructing dense pseudo-feature targets, we use scene geometry to
constrain the unresolved fine-scale structure. Depth and surface normals
provide local geometric cues, while geometric discontinuities constrain
relative feature similarities across boundaries.

The source tokens are first refined by a lightweight local refiner
$R_\phi$ and then passed to an image-guided upsampler $U_\theta$:
\begin{equation}
    F_h
    =
    U_\theta\!\left(I, R_\phi(F_c)\right).
    \label{eq:fred_forward}
\end{equation}
The full-resolution VFM observations $F_a$ supervise feature values at the
anchor grid, whereas geometry-derived objectives constrain the unresolved
finer-scale structure. The VFM remains frozen throughout training. FRED is
not tied to a particular upsampling architecture;
Sec.~\ref{sec:architecture_instantiation} describes our default NAF-based
realization.

Throughout the section, we use
$\hat f = f/\|f\|_2$ and define cosine distance as
\begin{equation}
    d_{\mathrm{cos}}(f,g)
    =
    \frac{1}{2}\|\hat f-\hat g\|_2^2
    =
    1-\cos(f,g).
    \label{eq:cosine_distance}
\end{equation}

\subsection{FRED Supervision}
\label{sec:fred_supervision}

FRED combines a feature-preservation objective with two geometry-based structural constraints. Together, these objectives anchor the dense representation to observed VFM features while using geometric cues to guide its fine-scale spatial organization.

\subsubsection{Preserving Observed VFM Features}
\label{sec:anchor}

The full-resolution anchor features $F_a$ provide direct VFM observations
at the anchor grid. We therefore pool the dense prediction to this resolution
and enforce consistency with $F_a$:
\begin{equation}
    \mathcal{L}_{\mathrm{anc}}
    =
    \frac{1}{h_a w_a}
    \sum_q
    d_{\mathrm{cos}}
    \left(
        P(F_h)[q],
        F_a[q]
    \right),
    \label{eq:anchor_loss}
\end{equation}
where $q$ indexes locations on the anchor grid, and $P(\cdot)$ denotes
average pooling from the dense feature grid to the
$h_a\times w_a$ anchor resolution. In our default setting, $h_a=2h_c$ and $G=8h_c$, so $P$
corresponds to $4\times4$ average pooling.

This term preserves the VFM feature values that are directly observed
from the full-resolution image, while leaving finer-scale variation
unspecified. Consequently, no pixel-level VFM feature targets are required.

\subsubsection{Geometry-Guided Fine-Scale Structure}
\label{sec:geometry_guidance}

Although the dense VFM feature values are unavailable, the scene geometry provides fine-grained structural cues that can guide the spatial organization of dense representations. To leverage these cues, we introduce two complementary supervision objectives.

\vspace{0.5em}
\noindent
\textbf{Local geometry loss.}
A frozen geometry model provides depth
$d \in \mathbb{R}^{1\times G\times G}$ and surface normals
$n \in \mathbb{R}^{3\times G\times G}$, obtained from the input image and
resized to the supervision grid. Rather than treating these signals as direct VFM feature targets, we encourage them to be linearly recoverable from the dense representation through a lightweight linear projection
$g:\mathbb{R}^{C}\rightarrow\mathbb{R}^{4}$ as follows,
\begin{equation}
    \mathcal{L}_{\mathrm{geo}}
    =
    \frac{1}{G^2}
    \sum_p
    d_{\mathrm{cos}}
    \left(
        g(F_h[p]),
        [d;n][p]
    \right).
    \label{eq:geometry_loss}
\end{equation}
Here, we implement $g$ as a zero-initialized $1\times1$ projection. By restricting the readout to a low-dimensional linear mapping, we encourage geometric information to be directly accessible from the dense features, rather than relying on a more expressive prediction head. The geometry head is used only during training.

\vspace{0.5em}
\noindent
\textbf{Boundary Affinity Ranking.}
Depth and surface normal discontinuities indicate where local feature similarities should decrease, but they do not specify the feature vectors on either side of a boundary. We therefore supervise only the \emph{relative}
feature relation.

Let $\Omega$ denote supervision-grid locations with strong geometry gradients.
For each $p\in\Omega$, we estimate the local boundary orientation and sample
one feature pair across the boundary and one pair along it. We denote the
across-boundary pair by $a^{-},a^{+}$ and the along-boundary pair by
$\ell^{-},\ell^{+}$. Boundary affinity ranking (BAR) requires the along-boundary
pair to be more similar than the across-boundary pair:
\begin{equation}
    \mathcal{L}_{\mathrm{bar}}
    =
    \frac{1}{|\Omega|}
    \sum_{p\in\Omega}
    \max\left(
        0,\,
        \cos(a^{-},a^{+})
        -
        \cos(\ell^{-},\ell^{+})
        +
        m
    \right),
    \label{eq:bar_loss}
\end{equation}
where we set the margin $m=0.2$.

In our implementation, $\Omega$ consists of the top $10\%$ of supervision-grid locations ranked by geometry-gradient magnitude, and both feature pairs are sampled with a two-pixel offset. BAR thus focuses on locations with strong geometric boundary cues, encouraging meaningful local feature relationships without imposing predefined dense feature targets.

\vspace{0.5em}
\noindent
\textbf{Total objective.}
The full FRED objective is
\begin{equation}
    \mathcal{L}
    =
    \mathcal{L}_{\mathrm{anc}}
    +
    \lambda_{\mathrm{geo}}
    \mathcal{L}_{\mathrm{geo}}
    +
    \lambda_{\mathrm{bar}}
    \mathcal{L}_{\mathrm{bar}},
    \label{eq:fred_total}
\end{equation}
where both $\lambda_{\mathrm{geo}}$ and $\lambda_{\mathrm{bar}}$ are set to 0.5. Together, these three terms provide complementary supervision at different spatial scales: observed VFM features anchor the representation at the full-resolution anchor grid, geometric cues constrain local structure at finer spatial scales, and relative feature similarities are constrained near geometric boundaries. Importantly, none of these objectives requires explicit pixel-level VFM feature targets.

\subsection{Architecture Instantiation}
\label{sec:architecture_instantiation}

FRED does not require a specific upsampling architecture. Our primary
instantiation uses NAF~\cite{chambon2025nafzeroshotfeatureupsampling} as the image-guided upsampler and adds a lightweight local refiner before upsampling.

\vspace{0.5em}
\noindent
\textbf{Local token refiner.} The refiner $R_\phi$ operates on the source $h_c\times w_c$ token grid and consists of two Transformer blocks, each comprising local self-attention over a $7\times7$ neighborhood followed by a feed-forward network. Through local self-attention, each token aggregates information from its spatial neighbors, allowing the coarse representation to adapt before upsampling. In our NAF-based instantiation, image guidance controls the spatial mixing of source features, while the refiner updates the source tokens through local interactions before densification. The refined tokens are then passed to the image-guided upsampler, with both modules jointly optimized under the feature-preservation and geometry-guided supervision objectives.

Our default refiner is lightweight and contains 1.97M parameters. We also evaluate a 0.39M variant in the ablation study to separate the effect of the supervision objective from model capacity.

\vspace{0.5em}
\noindent
\textbf{Image-guided upsampling.}
Given the refined tokens $R_\phi(F_c)$ and image $I$, NAF produces the dense
feature field in Eq.~\eqref{eq:fred_forward}. The image provides high-resolution
spatial guidance, while the VFM features provide the values being propagated.
We keep the core NAF upsampling mechanism unchanged. The refiner and upsampler are optimized jointly in our primary configuration.

\subsection{Training and Inference}
\label{sec:training_inference}

FRED uses geometry only during training. The frozen geometry model,
linear geometry head $g$, and BAR construction are used to define
the structural objectives, but are not part of the deployed model.
At inference, only the local token refiner and the upsampler remain.
The supervision resolution and all training details are described in
Sec.~\ref{sec:setup}.

\subsection{Applying FRED to Other Upsamplers}
\label{sec:other_upsamplers}

Since FRED operates on the output feature field rather than on a particular upsampling mechanism, the same supervision can be applied to other architectures as long as their dense prediction can be pooled back to the
anchor grid. We therefore also evaluate FRED with existing upsamplers such
as AnyUp~\cite{wimmer2026anyup} and UPLiFT~\cite{walmer2026uplift}, without changing their core upsampling operators. These
experiments test whether FRED transfers beyond the specific NAF-based instantiation.

\section{Experiments}
\label{sec:experiments}

\subsection{Setup}
\label{sec:setup}

\textbf{Training.}
We train on ImageNet~\citep{deng2009imagenet} at
$512\times512$ for $50$k steps with batch size $4$ for NAF and AnyUp.
Following NAF, the source features are computed on a $2\times$ bilinearly
downsampled copy of each image ($\approx\!256^2$, corresponding to an
$18\times18$ token grid for a ViT backbone with patch size $14$), while
anchor features and geometry supervision are computed from the full
$512\times512$ image. Geometry supervision is applied at resolution
$G\times G$, where $G=8h_c$ and $h_c$ denotes the spatial size of the
source feature grid. The geometry teacher is a frozen Depth~Anything~v2
ViT-L~\citep{yang2024depthanythingv2}. It is used only to construct
$\mathcal{L}_{\mathrm{geo}}$ and $\mathcal{L}_{\mathrm{bar}}$, and is discarded
at inference together with the linear geometry head $g$.
We set $\lambda_{\mathrm{geo}}=\lambda_{\mathrm{bar}}=0.5$.
For BAR, we use margin $m=0.2$, an offset of two pixels on the supervision
grid, and define $\Omega$ as the top $10\%$ of locations by geometry-gradient
magnitude, thresholded per image.
For UPLiFT architecture, we train it under the FRED objective for $25$k steps with the setup above. 

\vspace{0.3em}
\noindent
\textbf{Evaluation.}
\emph{Semantic segmentation.}
Following the setting of ~\citep{couairon2025jafar}, we train a linear probe on Pascal VOC~\citep{everingham2010pascal}, ADE~\citep{zhou2017scene}, COCO~\citep{lin2014microsoft}, and CityScapes~\citep{cordts2016cityscapes}. In addition to aggregate mIoU, we report \textbf{mIoU\textsubscript{bnd}},
the mIoU restricted to pixels within $2$\,px of an object boundary.
Aggregate mIoU is dominated by object interiors, where an upsampler has little
to change; mIoU\textsubscript{bnd} isolates the boundary regime targeted by our method.

\emph{Feature propagation.}
We evaluate video object segmentation on DAVIS~\citep{perazzi2016davis} by
$k$-NN label propagation on the upsampled features at the native
$476\times840$ resolution ($k=20$, the last $7$ frames as references, a
spatial neighborhood of radius $24$, features upsampled $3\times$).

\emph{Depth.}
We train a linear depth probe on NYUv2~\citep{silberman2012indoor} and report
$\delta_1$, using the official Silberman split (795 training and 654 test images) for 10 epochs at
batch size 1. This is not the Probe3D protocol~\citep{elbanani2024probing} used by NAF and AnyUp, which
trains on the roughly 30k-frame NYU-GeoNet annotations and tests on the same 654 images.

\emph{Surface normals.} On the same NYUv2 split we train a $1\times1$ convolutional prediction head with three output channels, trained for $10$ epochs
at batch size $1$ at $448^2$ under a cosine loss, with predictions normalized to unit length.
NYUv2 provides no normal annotations for this split, so ground truth is derived by least-squares
plane fits over $9\times9$ neighborhoods of the official depth maps.
\subsection{Main Results}
\vspace{0.3em}
\noindent
\textbf{Comparison with Feature Upsamplers.}
Table~\ref{tab:main} compares FRED with recent upsamplers on DINOv2-S~\citep{oquab2023dinov2} and SigLIP-B~\citep{tschannen2025siglip}. Backbone-agnostic methods such as NAF transfer upsampling rule learned from spatially strong DINO features to other backbones, whereas backbone-specific methods such as UPLiFT and JAFAR are trained directly on the target representation. The latter can preserve region-level semantics well, but when the backbone itself has weaker spatial organization, its supervision may provide limited guidance for fine-grained correspondence. This difference is most obvious on SigLIP-B. UPLiFT and JAFAR remain competitive on VOC mIoU, but their DAVIS performance drops substantially. For example, UPLiFT reaches $79.22$ mIoU but only $63.40$ J\&F, compared with NAF at $77.73$ and $67.10$. A linear semantic probe can tolerate local spatial distortion, whereas DAVIS $k$-NN propagation depends directly on local feature similarity and is therefore more sensitive to spatial ambiguity and correspondence errors. FRED targets this gap. Although zero-shot NAF already transfers a strong spatial prior from DINO, training FRED directly on SigLIP-B further improves boundary mIoU from \(64.36\) to \(68.37\) and DAVIS J\&F from \(67.10\) to \(68.00\). Applied to UPLiFT, the gains reach $+10.89$ boundary mIoU and $+8.75$ J\&F. On the spatially stronger DINOv2-S, the gains are smaller but consistent.

\begin{table}[t]
\centering
\scriptsize
\setlength{\tabcolsep}{1.6pt}
\renewcommand{\arraystretch}{1.12}
\caption{
\textbf{Comparison with feature upsamplers on DINOv2-S and SigLIP-B.}
VOC reports aggregate and boundary mIoU; DAVIS reports $k$-NN
label propagation J\&F.
Bold denotes the best
result per metric.}
\label{tab:main}
\begin{tabularx}{\columnwidth}{@{}Xrrrrrr@{}}
\toprule
& \multicolumn{4}{c}{Pascal VOC}
& \multicolumn{2}{c}{DAVIS} \\
\cmidrule(lr){2-5}
\cmidrule(l){6-7}
& \multicolumn{2}{c}{DINOv2-S}
& \multicolumn{2}{c}{SigLIP-B}
& DINOv2-S & SigLIP-B \\
Method
& mIoU & mIoU$_{\rm bnd}$
& mIoU & mIoU$_{\rm bnd}$
& J\&F & J\&F \\
\midrule
Bilinear
& 81.66 & 57.82
& 71.88 & 51.50
& 66.50 & 59.35 \\

FeatUp
& 83.31 & 63.65
& 71.27 & 50.11
& 69.10 & 60.01 \\

JAFAR
& 84.27 & 71.16
& 77.21 & 61.47
& 67.60 & 59.20 \\

LoftUp
& 84.46 & 68.65
& -- & --
& 65.20 & -- \\

AnyUp
& 84.21 & 70.58
& 78.54 & 64.26
& 72.80 & 64.66 \\

UPLiFT
& 85.09 & 72.07
& 79.22 & 58.49
& 74.10 & 63.40 \\

NAF
& 84.40 & 69.74
& 77.73 & 64.36
& 73.50 & 67.10 \\

\rowcolor{fredbg}
\textbf{NAF + FRED}
& 85.20 & 72.74
& \textbf{81.71} & 68.37
& 74.20 & 68.00 \\

\rowcolor{fredbg}
\textbf{UPLiFT + FRED}
& \textbf{85.25} & \textbf{74.45}
& 81.05 & \textbf{69.38}
& \textbf{76.00} & \textbf{72.15} \\
\bottomrule
\end{tabularx}
\end{table}

\vspace{0.3em}
\noindent
\textbf{Across datasets and tasks.}
Table~\ref{tab:appendix-cross} evaluates FRED across semantic segmentation,
geometry, and video propagation. On the spatially strong DINOv2-S, FRED
remains competitive with modest gains. The effect is
larger on SigLIP-B. In particular, FRED improves ADE20K mIoU from $40.41$
to $42.46$, nearly closing the gap to DINOv2-S, while also
improving geometry and DAVIS propagation. This suggests that the spatial organization required by dense tasks can be improved separately, offering a path toward language-aligned features with stronger dense localization.

\begin{table}[t]
\centering
\scriptsize
\setlength{\tabcolsep}{2pt}
\renewcommand{\arraystretch}{1.12}
\caption{
\textbf{Cross-dataset and cross-task transfer.}
We evaluate DINOv2-S and SigLIP-B on semantic
segmentation, NYUv2 geometry
(depth $\delta_1$ and surface normals), and DAVIS
($k$-NN $\mathcal{J}\&\mathcal{F}$). Bold denotes the best
result per metric.
}
\label{tab:appendix-cross}
\begin{tabularx}{\columnwidth}{@{}Xrrrrrrr@{}}
\toprule
& \multicolumn{3}{c}{Semantic seg.}
& \multicolumn{3}{c}{Geometry (NYUv2)}
& Video \\
\cmidrule(lr){2-4}
\cmidrule(lr){5-7}
\cmidrule(l){8-8}
Method
& ADE & COCO & City
& Depth & \multicolumn{2}{c}{Normals}
& DAVIS \\
& mIoU & mIoU & mIoU
& $\delta_1 \uparrow$
& Med.$\downarrow$ & Acc@22.5$\uparrow$
& J\&F$\uparrow$ \\
\midrule
\multicolumn{8}{@{}l}{\textit{DINOv2-S}} \\
Bilinear
    & 40.30 & 59.53 & 59.79 & 0.7172
    & 37.52 & 28.25 & 66.50 \\
AnyUp
    & 42.10 & 62.10 & 61.48 & 0.7577
    & 36.57 & 29.79 & 72.80 \\
NAF
    & 42.59 & 62.16 & \textbf{63.89} & 0.7568
    & 36.86 & 29.20 & 73.50 \\
\rowcolor{fredbg}
\textbf{NAF + FRED}
    & \textbf{42.90} & \textbf{62.44}
    & 63.69 & \textbf{0.7627}
    & \textbf{35.75} & \textbf{30.96}
    & \textbf{74.20} \\
\midrule
\multicolumn{8}{@{}l}{\textit{SigLIP-B}} \\
Bilinear
    & 36.22 & 51.64 & 52.95 & 0.5872
    & 44.27 & 20.36 & 59.35 \\
AnyUp
    & 40.71 & 58.26 & 54.52 & 0.6789
    & 43.06 & 22.02 & 64.66 \\
NAF
    & 40.41 & 57.27 & 58.15 & 0.6626
    & 43.29 & 21.68 & 67.10 \\
\rowcolor{fredbg}
\textbf{NAF + FRED}
    & \textbf{42.46} & \textbf{60.83}
    & \textbf{58.54} & \textbf{0.7015}
    & \textbf{39.58} & \textbf{25.79}
    & \textbf{68.00} \\
\bottomrule
\end{tabularx}
\end{table}

\vspace{0.3em}
\noindent
\textbf{Across Upsamplers.} FRED is not tied to a particular upsampling operator. Its structural
supervision and local token refiner can be applied to existing
upsamplers while leaving their core mechanisms unchanged.
Table~\ref{tab:transfer} evaluates this transfer on AnyUp and UPLiFT
with two strong backbones. FRED consistently improves both settings. On AnyUp with DINOv2-B,
it gains $+1.39$ VOC mIoU and $+2.08$ DAVIS J\&F. On the stronger
UPLiFT with DINOv3-L, FRED further improves VOC mIoU from $88.61$
to $89.62$ and DAVIS from $73.34$ to $76.75$. These results show that FRED complements
different upsampling architectures without redesigning
their underlying operators.

\begin{table}[t]
\centering
\footnotesize
\setlength{\tabcolsep}{4pt}
\renewcommand{\arraystretch}{1.12}
\caption{
\textbf{Transfer of FRED across upsampling architectures.} Bold denotes the best
result per metric.
}
\label{tab:transfer}
\begin{tabularx}{\columnwidth}{Xcc}
\toprule
Setting & VOC mIoU $\uparrow$
        & DAVIS J\&F $\uparrow$ \\
\midrule
AnyUp (DINOv2-B)
    & 85.55 & 70.90 \\
\rowcolor{fredbg}
\quad + FRED
    & \textbf{86.94} \gain{+1.39}
    & \textbf{72.98} \gain{+2.08} \\
\midrule
UPLiFT (DINOv3-L)
    & 88.61 & 73.34 \\
\rowcolor{fredbg}
\quad + FRED
    & \textbf{89.62} \gain{+1.01}
    & \textbf{76.75} \gain{+3.41} \\
\bottomrule
\end{tabularx}
\end{table}

\vspace{0.3em}
\noindent
\textbf{Qualitative analysis.}
Figure~\ref{fig:pca_vis} projects NAF and FRED features into the same
zero-shot PCA basis. FRED shows sharper object boundaries and finer spatial
structure on both backbones, with the effect more evident on SigLIP-B. This
is consistent with our interpretation that FRED provides larger spatial
corrections when the source representation is less well localized.

\subsection{Ablations}
\label{sec:ablations}

\paragraph{Role of the local token refiner.}
Table~\ref{tab:ablation_sup_arch} separates the effect of supervision from
that of token refinement. Dense regression uses interpolated feature targets,
while FRED supervises observed feature values and
structural constraints. Adding the refiner improves dense regression trained with SigLIP,
especially on DAVIS ($51.87 \rightarrow 60.33$ J\&F), but still falls well
below zero-shot NAF. In contrast, FRED without the refiner already reaches
$67.27$ boundary mIoU, showing that the structural objective itself provides
strong fine-scale supervision. The refiner then mainly improves feature
propagation, raising DAVIS from $61.16$ to $68.00$ J\&F while further
improving boundary mIoU to $68.37$. 

\begin{table}[t]
\centering
\footnotesize
\setlength{\tabcolsep}{3pt}
\renewcommand{\arraystretch}{1.18}
\caption{
\textbf{Ablation of local token refinement
on SigLIP-B under different training objectives. }
NAF (scratch) is trained directly on SigLIP-B, whereas NAF (zero-shot)
uses the released model trained on DINOv3-B. Bold denotes the best
result per metric.
}
\label{tab:ablation_sup_arch}
\begin{tabularx}{\columnwidth}{
@{}Xcc!{\vrule width 0.35pt}cc
!{\vrule width 0.35pt}
>{\columncolor{fredbg}}c
>{\columncolor{fredbg}}c@{}
}
\toprule
& \multicolumn{2}{c}{NAF}
& \multicolumn{2}{c}{Dense regression}
& \multicolumn{2}{c}{FRED (Ours)} \\
\cmidrule(lr){2-3}
\cmidrule(lr){4-5}
\cmidrule(l){6-7}
Metric
& Scratch & ZS
& no ref. & + ref.
& no ref. & + ref. \\
\midrule
VOC mIoU
& 79.73 & 77.73
& 79.54 & 80.10
& 81.01 & \textbf{81.71} \\
VOC mIoU$_{\mathrm{bnd}}$
& 59.89 & 64.36
& 57.01 & 60.20
& 67.27 & \textbf{68.37} \\
DAVIS J\&F
& 59.10 & 67.10
& 51.87 & 60.33
& 61.16 & \textbf{68.00} \\
\bottomrule
\end{tabularx}
\end{table}

Figure~\ref{fig:refiner_pca} shows how this adaptation depends on the source backbone. DINOv2-B changes little after refinement, consistent with its already strong spatial organization. The effect becomes substantially larger on SigLIP-B and strongest on ConvNeXt-S, where refinement visibly reorganizes both the coarse tokens and the resulting dense features. Plain refinement already provides substantial adaptation, while FRED produces a more structured HR representation, particularly on the spatially weaker backbones. This supports the role of the refiner as a backbone-dependent adaptation stage before image-guided upsampling.

\vspace{0.3em}
\noindent
\textbf{Structural supervision versus dense pseudo-targets.}
Table~\ref{tab:e1-supervision} compares FRED with three forms of dense
feature regression under the same NAF + refiner architecture. Dense regression directly interpolates the observed VFM
features to the supervision resolution. The LoftUp-style target further uses
SAM masks to refine the interpolated features around object regions and
boundaries. Dense regression produces highly similar neighboring features
(nb-cos $0.975$), and the LoftUp-style target smooths them further
($0.988$), with weak within-versus-cross boundary separation
($\Delta S=0.042$ and $0.044$). Adding the same geometry and BAR constraints
used by FRED substantially improves dense regression, reaching $67.73$
boundary mIoU and $\Delta S=0.135$. However, it remains smoother than FRED
(nb-cos $0.960$ vs.\ $0.945$) and gives weaker boundary separation
(Cross $0.842$ vs.\ $0.805$; $\Delta S=0.135$ vs.\ $0.160$).
FRED consequently achieves better boundary accuracy and DAVIS propagation,
despite similar aggregate VOC mIoU. This comparison suggests that the gain
comes not only from geometric supervision, but also from leaving unobserved
fine-scale feature values unspecified. 

\begin{table}[t]
\centering
\scriptsize
\setlength{\tabcolsep}{1.5pt}
\renewcommand{\arraystretch}{1.18}
\caption{
\textbf{Ablation of dense supervision targets on SigLIP-B.}
Gains in parentheses are relative to NAF trained
from scratch on SigLIP-B.
\textbf{nb-cos} is the mean cosine similarity between
adjacent output tokens.
\textbf{Cross} denotes cross-boundary cosine similarity;
$\Delta S$ measures the difference between within-object
and cross-boundary similarity at matched pixel
displacement ($d=8$).
Structural metrics are measured without the refiner.
The native-grid teacher has nb-cos 0.596
(coarse-grid reference only).
}
\label{tab:e1-supervision}
\begin{tabularx}{\columnwidth}{@{}Xrrrrrr@{}}
\toprule
& \multicolumn{2}{c}{Pascal VOC}
& DAVIS
& \multicolumn{3}{c}{Feature Structure} \\
\cmidrule(lr){2-3}
\cmidrule(lr){4-4}
\cmidrule(l){5-7}
Supervision
& mIoU
& mIoU$_{\mathrm{bnd}}$
& $\mathcal{J}\&\mathcal{F}$
& nb-cos
& Cross $\downarrow$
& $\Delta S \uparrow$ \\
\midrule
NAF {\smallnote{scratch}}
& 79.73
& 59.89
& 59.10
& 0.974 & 0.922 & 0.064 \\
NAF {\smallnote{zero-shot}}
& 77.73 \gain{-2.00}
& 64.36 \gain{+4.47}
& 67.10 \gain{+8.00}
& 0.916 & \textbf{0.805} & 0.159 \\
\midrule
Dense regression
& 80.10 \gain{+0.37}
& 60.20 \gain{+0.31}
& 60.33 \gain{+1.23}
& 0.975 & 0.949 & 0.042 \\
\shortstack[l]{Dense reg.\\[-1pt]
  {\tiny(+ Geo. + BAR)}}
& 81.63 \gain{+1.90}
& 67.73 \gain{+7.84}
& 65.00 \gain{+5.90}
& 0.960 & 0.842 & 0.135 \\
LoftUp-style SAM$^\dagger$
& 80.78 \gain{+1.05}
& 63.37 \gain{+3.48}
& 62.49 \gain{+3.39}
& 0.988 & 0.951 & 0.044 \\
\midrule
\rowcolor{fredbg}
\textbf{FRED (ours)}
& \textbf{81.71} \gain{+1.98}
& \textbf{68.37} \gain{+8.48}
& \textbf{68.00} \gain{+8.90}
& 0.945
& \textbf{0.805}
& \textbf{0.160} \\
\bottomrule
\end{tabularx}
\end{table}

\vspace{0.3em}
\noindent
\textbf{Components ablation.}
Table~\ref{tab:ablation_components} shows that the three objectives play
different roles. The anchor matches pooled dense features to the observed VFM tokens,
the geometry loss encourages the upsampled features to be consistent with
observed depth and surface-normal structure through a linear projection, and
BAR constrains relative feature similarity around geometric discontinuities. Adding geometry to the anchor improves all three metrics, with the largest
gain in VOC semantic probing. Adding BAR on top of Anchor+Geo leaves VOC
mIoU nearly unchanged, but improves boundary mIoU by $1.19$ points and DAVIS
by $2.62$ J\&F. This is consistent with BAR primarily affecting local feature
relations near boundaries, which are better captured by boundary-sensitive
and propagation metrics than by semantic probing dominated by
object interiors.

\begin{table}[t]
\centering
\footnotesize
\setlength{\tabcolsep}{3pt}
\renewcommand{\arraystretch}{1.12}
\caption{
\textbf{Component ablation of FRED on SigLIP-B.}
We ablate pooled feature anchoring, geometric
loss, and boundary affinity ranking (BAR).
NAF trained from scratch on SigLIP-B and the
released zero-shot NAF serve as references.
Bold denotes the best result per metric.
}
\label{tab:ablation_components}
\begin{tabularx}{\columnwidth}{@{}lcccXrrr@{}}
\toprule
& \multicolumn{3}{c}{Components}
& \multicolumn{2}{c}{Pascal VOC}
& DAVIS \\
\cmidrule(lr){2-4}
\cmidrule(lr){5-6}
\cmidrule(l){7-7}
Setting & Anchor & Geo. & BAR
& mIoU & mIoU$_{\mathrm{bnd}}$
& $\mathcal{J}\&\mathcal{F}$ \\
\midrule
NAF (scratch)
& -- & -- & --
& 79.73 & 59.89 & 59.10 \\
NAF (zero-shot)
& -- & -- & --
& 77.73 & 64.36 & 67.10 \\
\midrule
Anchor only
& $\checkmark$ & -- & --
& 78.74 & 61.09 & 62.91 \\
Anchor + Geo.
& $\checkmark$ & $\checkmark$ & --
& \textbf{81.87} & 67.18 & 65.38 \\
Anchor + BAR
& $\checkmark$ & -- & $\checkmark$
& 79.31 & 65.20 & 62.22 \\
\rowcolor{fredbg}
\textbf{FRED (ours)}
& $\checkmark$ & $\checkmark$ & $\checkmark$
& 81.71 & \textbf{68.37}
& \textbf{68.00} \\
\bottomrule
\end{tabularx}
\end{table}

\vspace{0.3em}
\noindent
\textbf{Refiner capacity.} Table~\ref{tab:ablation_refiner_siglip} varies the size of the local
refiner added to NAF on SigLIP-B. The refiner remains lightweight, ranging
from $0.39$M to $1.97$M parameters. VOC performance changes little across
this $5\times$ range, with mIoU varying by only $0.44$ and boundary mIoU
by $0.63$. DAVIS is more sensitive to refiner capacity: reducing either
depth or width alone retains most of the gain, whereas reducing both lowers
J\&F from $68.00$ to $65.50$.

\subsection{Efficiency}
\label{sec:efficiency}

All geometry-derived supervision is discarded after training, so the deployed model is the refiner
plus the upsampler, and the inference cost is that of the upsampler alone plus the refiner's cost at
the source token grid. Upsampling a $32^2$ token grid to a pixel-dense $448^2$ feature field on one
RTX~A6000 at batch size $1$ in fp32, averaged over $20$ runs, takes $67.0$\,ms and $1.8$\,GB for
FRED against $65.9$\,ms and $1.8$\,GB for the unmodified upsampler; the refiner adds about one
millisecond, because it runs at the source token grid rather than the output grid. For reference, UPLiFT
takes $75.0$\,ms and $9.1$\,GB and AnyUp $161.5$\,ms and $7.9$\,GB under the identical measurement.
\begin{table}[t]
\centering
\footnotesize
\setlength{\tabcolsep}{4pt}
\caption{\textbf{Refiner capacity on SigLIP-B under the FRED objective. }Bold denotes the best
result per metric.}
\label{tab:ablation_refiner_siglip}
\begin{tabularx}{\columnwidth}{Xrrrr}
\toprule
 & & \multicolumn{2}{c}{Pascal VOC} & DAVIS \\
\cmidrule(lr){3-4}\cmidrule(l){5-5}
Refiner & Params & mIoU & mIoU$_{\mathrm{bnd}}$ & J\&F \\
\midrule
NAF (scratch)& -- & 79.73 & 59.89 & 59.10 \\
NAF (zero-shot) 
& -- & 77.73 & 64.36 & 67.10 \\
\midrule
\rowcolor{fredbg}
\textbf{$k{=}7$, 2L, $d{=}256$} & 1.97M & 81.71 & \textbf{68.37} & \textbf{68.00} \\
1L                     & 0.99M & 81.28 & 67.74 & 67.50 \\
$d{=}128$              & 0.59M & \textbf{81.72} & 68.22 & 66.60 \\
no FFN                 & 0.92M & 81.69 & 68.06 & 67.20 \\
$d{=}128$, 1L          & 0.39M & 81.46 & 68.18 & 65.50 \\
\bottomrule
\end{tabularx}
\end{table}

\section{Discussion and Limitations}
\label{sec:discussion}

\textbf{Supervision and token adaptation.}
FRED is built around two observations. First, VFM feature values are directly observed at the full-resolution anchor grid, while the feature values between these observations remain unknown. We therefore preserve the observed values and use geometry to constrain properties and relations at unresolved locations. Second, the source representation may benefit from local adaptation before densification. In our NAF-based instantiation, the image-guided upsampler determines how source features are spatially mixed, while the refiner allows neighboring source tokens to adapt beforehand. Our ablations show that these two roles are complementary. On SigLIP-B, training NAF from scratch improves aggregate VOC accuracy but substantially reduces boundary accuracy and DAVIS propagation. FRED without the refiner recovers most of the boundary quality, but DAVIS remains low. Adding the refiner raises DAVIS from $61.16$ to $68.00$ while changing VOC mIoU only modestly. This suggests that structural supervision improves local organization, while the refiner allows the source tokens to adapt in a way that supports more reliable feature correspondence.

\vspace{0.3em}
\noindent
\textbf{Limitations.}
FRED uses geometry predicted by an external frozen model during training. Errors or domain bias in these predictions can therefore affect the learned representation. The current losses are also local and do not directly supervise long-range or temporal correspondence. In addition, improvements are not uniform across all readouts, and different architectures vary in how effectively geometric constraints can
be translated into changes in the dense representation. Future work could explore more transferable token adaptation, global geometry-aware upsampling, and direct supervision of temporal or long-range correspondence.

\section{Conclusion}
\label{sec:conclusion}
We introduce FRED for dense feature upsampling without dense feature targets.
FRED preserves directly observed feature values at the full-resolution
anchor grid and uses geometry to constrain unresolved fine-scale structure. A lightweight local
refiner adapts coarse features before upsampling, while pooled feature
consistency, a training-only depth-and-normal projection, and boundary affinity
ranking provide complementary supervision during training. Across backbones,
datasets, and upsampling architectures, FRED improves boundary-sensitive
representation quality and feature propagation. The gains are particularly
large for spatially weaker representations, while consistent improvements on
strong DINO backbones show that the benefit is not limited to
correcting weak source features. This suggests that even strong coarse representations leave fine-scale structure unresolved, making dense feature upsampling complementary to advances in backbone quality.

\section*{LLM Usage Statement}
Generative AI tools were used solely for brainstorming and language polishing. They were not used to generate data or experimental results, formulate mathematical claims, design experiments, implement methods, or interpolate results. All AI-assisted text was carefully reviewed, revised, and verified by the authors, who take full responsibility for the final content of this work.

{
    \small
    \bibliographystyle{ieeenat_fullname}
    \bibliography{main}
}

\clearpage
\appendix
\maketitlesupplementary

\section{Overview}
\label{sec:supp_overview}

This supplementary material provides additional implementation details,
evaluation protocols, and analysis for FRED. We first clarify the source,
anchor, and dense resolutions used during training
(Sec.~\ref{sec:supp_impl}). We then provide detailed evaluation protocols
(Sec.~\ref{sec:supp_eval}), additional analysis of the supervision design
(Sec.~\ref{sec:supp_dense_controls}), and further analysis of source-token
refinement (Sec.~\ref{sec:supp_refiner}). We conclude with additional
cross-backbone results, open-vocabulary evaluation and qualitative examples.

In this Supplementary Material, we use the same notation as the main paper.
A frozen VFM extracts source tokens
$F_c\in\mathbb{R}^{C\times h_c\times w_c}$ from a downsampled image and,
during training, full-resolution anchor features
$F_a\in\mathbb{R}^{C\times h_a\times w_a}$. The upsampler predicts a dense
feature field $F_h\in\mathbb{R}^{C\times G\times G}$.

\section{Additional Implementation Details}
\label{sec:supp_impl}

\subsection{Source, Anchor, and Dense Resolutions}
\label{sec:supp_resolution}

FRED separates the feature grid used as the upsampler input from the grid
used to provide direct VFM observations. Following NAF, the source features
are extracted from a $2\times$ bilinearly downsampled image. For a ViT with patch size $14$, a $512\times512$ training image produces an approximately $18\times18$ source-token grid.
Anchor features are obtained on the full-resolution image.

In our default setting,
\begin{equation}
    h_a = 2h_c,\qquad
    w_a = 2w_c,\qquad
    G = 8h_c .
\end{equation}
Thus, pooling the dense prediction from the $G\times G$ supervision grid
to the anchor grid corresponds to $4\times4$ average pooling in the default
configuration. $F_c$ is the representation refined and propagated by the
upsampler, $F_a$ provides direct feature-value supervision, and $F_h$ is
constrained by geometric supervision at unresolved locations.

\subsection{Geometry Preprocessing}
\label{sec:supp_geometry_preproc}

A frozen Depth Anything v2 teacher predicts depth at the full image
resolution. Surface normals are derived from the same depth map by
back-projecting it to camera-space points under a fixed $60^\circ$ horizontal
field of view, computing local tangents with central differences, and taking
their normalized cross product. Depth and normals are then area-averaged to
the $G\times G$ supervision grid and standardized per channel per image before
entering the geometry loss.

For BAR, the standardized depth and normal channels are concatenated and
differentiated by central differences on the supervision grid. The gating
score at each location is the $\ell_1$ norm of these gradients summed over
channels and over both axes, thresholded at the per-image $90$th percentile
(top $10\%$). At each gated location, the axis with the larger gradient
magnitude determines which of the two symmetric pairs $(p{-}d,\,p{+}d)$
along $x$ and $y$ is treated as cross-boundary; the other serves as the
along-boundary pair. Pair cosines are computed on $\ell_2$-normalized
per-token features.

\subsection{Local Token Refiner}
\label{sec:supp_refiner_impl}

The default refiner consists of two local Transformer blocks. Each block
contains self-attention over a $7\times7$ neighborhood followed by a
feed-forward network. The refiner operates only on the source-token grid,
so its computational cost is small compared with processing the dense output
grid.

The refiner is deliberately placed \emph{before} densification. In our
NAF-based instantiation, image guidance controls how source features are
spatially mixed, while the refiner allows neighboring source tokens to adapt
through local interactions before this mixing is applied.

\section{Detailed Evaluation Protocols}
\label{sec:supp_eval}

\subsection{Semantic Segmentation}
\label{sec:supp_semseg}

We evaluate semantic segmentation using linear probes on Pascal VOC,
ADE20K, COCO, and Cityscapes. In addition to aggregate mIoU, we report
boundary mIoU, computed only on pixels within two pixels of an object
boundary. The latter emphasizes the spatial regime most directly affected
by feature upsampling.

The probe is a single $1{\times}1$ convolution from the feature dimension to
the number of classes, trained with cross-entropy using AdamW at batch size $2$. Images are resized and
center-cropped to $448^2$ with no further augmentation. The upsampler
produces dense features at this input resolution. Probe logits are
bilinearly interpolated to the label grid, and labels are resized with
nearest-exact interpolation. Boundary mIoU is computed on pixels within $2$
pixels of a ground-truth object boundary (bands at $5/10/20$ pixels are also
recorded).

Probe schedules are adapted to the training-set size of each dataset, and
are identical across all compared upsamplers within a dataset. Pascal VOC
($21$ classes) and Cityscapes ($19$ classes) use $20$ epochs at learning
rate $5\times10^{-4}$. The larger datasets use $5$ epochs: ADE20K
($150$ classes $+$ background) at learning rate $5\times10^{-4}$, and
COCO-Stuff ($27$ coarse classes) at learning rate $5\times10^{-3}$.

\subsection{DAVIS Label Propagation}
\label{sec:supp_davis}

We evaluate feature correspondence through $k$-NN label propagation on
DAVIS. Upsampled features are evaluated at the native $476\times840$
resolution using $k=20$ following NAF, the previous seven frames as references, and a
spatial search neighborhood of radius $24$. Features are upsampled by
$3\times$ for this evaluation (NAF reports $2\times$); we use $3\times$ since it is the
quality optimum for every compared upsampler (about $+2$ J\&F over
$2\times$, with $4\times$ degrading again) and makes the evaluation more
sensitive to upsampler quality. All methods are re-evaluated under this
same protocol, and conclusions are unchanged under the $2\times$,
$k{=}5$, $r{=}12$ variant used by prior work.

Features are $\ell_2$-normalized per pixel and compared by cosine
similarity; the affinity is $\exp(\cos/0.1)$. For each target pixel, keys
are restricted to a spatial neighborhood of radius $24$ on the propagation
grid, the top $k{=}20$ keys across all reference frames are retained, and
their affinities are renormalized to sum to one. Per-object soft masks (one
channel per object, including background) are propagated as the
affinity-weighted sum of the reference mask channels and renormalized per
frame; the final label is the per-pixel argmax. The first frame with its
ground-truth mask is always included among the references, together with
the seven most recent frames and their predicted masks (FIFO).

\subsection{Depth and Surface Normals}
\label{sec:supp_geometry_eval}

For NYUv2 depth, we train a linear depth probe on the official Silberman
split and report $\delta_1$. The probe is trained for ten epochs with batch
size $1$. For surface normals, we train a $1\times1$ prediction head with
three output channels under a cosine loss, with predictions normalized to
unit length. Since the selected NYUv2 split does not provide surface-normal
annotations, normals are derived from the official depth maps by local
least-squares plane fitting over $9\times9$ neighborhoods.

Both geometry probes use the same optimizer protocol as the segmentation
probe (AdamW, learning rate $5\times10^{-4}$, cosine annealing) at $448^2$
input resolution. The depth head is trained with the scale-invariant log
loss (SigLoss) plus a gradient-matching loss with weight $0.5$, with valid
depths in $[10^{-3}, 10]$\,m.

\subsection{Definition of Feature-Structure Metrics}
\label{sec:supp_structure_metrics}

We use three complementary statistics to characterize local structure.

\paragraph{Adjacent-token cosine similarity (nb-cos).}
Let $\mathcal{N}$ denote adjacent pairs on the dense output grid. We report
\begin{equation}
S_{\mathrm{adj}}
=
\frac{1}{|\mathcal{N}|}
\sum_{(p,q)\in\mathcal{N}}
\cos(F_h[p],F_h[q]).
\end{equation}
A larger value indicates a smoother local representation. Because the native
teacher grid has a different spatial step, its nb-cos value is reported only
as a coarse-grid reference.

\paragraph{Cross-boundary similarity.}
We sample pairs separated by a semantic object boundary at a fixed pixel
displacement and report their mean cosine similarity. Lower values indicate
stronger separation across object boundaries.

\paragraph{Matched-distance separation.}
We compare within-object and cross-boundary pairs at the same displacement
$d$:
\begin{equation}
\Delta S(d)
=
S_{\mathrm{within}}(d)
-
S_{\mathrm{cross}}(d).
\end{equation}
The main paper uses $d=8$. Matching the displacement reduces the influence of
distance alone and more directly measures whether feature similarity reflects
object structure.

\section{Additional Analysis of Supervision}
\label{sec:supp_supervision_analysis}

\subsection{Auxiliary Supervision Controls}
\label{sec:supp_dense_controls}

We further examine whether the improvement comes from the geometric signal
itself or from how it is used. Table~\ref{tab:supp_supervision} compares two
ways of introducing the same auxiliary information. In FRED, the extra
signal is predicted from the dense features through a linear head and acts as
a structural constraint. In the dense-regression baseline, the extra
channels are appended directly to the interpolated feature target, with their
scale matched using the same variance budget.

\begin{table}[t]
\centering
\scriptsize
\setlength{\tabcolsep}{2.5pt}
\renewcommand{\arraystretch}{1.18}
\caption{
\textbf{Auxiliary supervision controls on DINOv2-B.}
We vary the supervision signal used as a structural constraint (top) or
appended to the dense regression target (bottom).
\textbf{nb-cos} is the mean cosine similarity between adjacent output tokens;
zero-shot NAF has nb-cos $0.924$.
}
\label{tab:supp_supervision}
\begin{tabularx}{\columnwidth}{@{}Xrrrr@{}}
\toprule
& \multicolumn{2}{c}{Pascal VOC}
& DAVIS & \\
\cmidrule(lr){2-3}
\cmidrule(lr){4-4}
Auxiliary content
& mIoU
& mIoU$_{\mathrm{bnd}}$
& $\mathcal{J}\&\mathcal{F}$
& nb-cos \\
\midrule
NAF {\smallnote{zero-shot}} & 86.37 & 71.35 & 73.60 & 0.924 \\
\midrule
\multicolumn{5}{@{}l}{\emph{Constraint form}} \\
\rowcolor{fredbg}
\textbf{depth $+$ normals (FRED)}
& \textbf{87.26} & \textbf{74.88} & \textbf{74.80} & 0.916 \\
normals only
& 87.07 & 74.60 & 74.31 & 0.919 \\
depth only
& 84.31 & 62.87 & 61.96 & 0.951 \\
random projection
& 86.97 & 71.41 & 71.19 & 0.920 \\
\midrule
\multicolumn{5}{@{}l}{\emph{Concatenation form}} \\
depth $+$ normals
& 87.17 & 73.54 & 71.50 & 0.944 \\
SAM one-hot masks
& 87.03 & 71.00 & 68.62 & 0.952 \\
none
& 87.06 & 70.92 & 68.50 & 0.950 \\
\bottomrule
\end{tabularx}
\end{table}

The controls show two main trends. First, directly regressing an
interpolated dense feature target produces a smoother representation. This
remains true when the target is augmented with additional structural
information: all concatenation variants have higher nb-cos than zero-shot NAF
($0.944$--$0.952$ vs.\ $0.924$) and lower DAVIS performance. Appending depth
and normals improves boundary accuracy, but does not remove the smoothing
introduced by dense feature regression. Replacing geometry with SAM masks
gives almost the same result as using no auxiliary signal ($68.62$ vs.\
$68.50$ J\&F).

Second, the content of the structural constraint matters when the dense
feature values are left unspecified. A random projection changes nb-cos only
slightly ($0.920$ vs.\ $0.924$) and does not improve boundary accuracy,
showing that an additional prediction loss alone is insufficient. Surface
normals account for most of the gain of full FRED, whereas depth alone performs
substantially worse and produces a much smoother representation
(nb-cos $0.951$). Together, these controls separate the effect of the
supervision signal from the effect of the supervision form: informative
geometry helps, while direct regression to interpolated dense feature targets
still suppresses local feature variation.

\section{Additional Analysis of Source-Token Refinement}
\label{sec:supp_refiner}

\subsection{Backbone-Dependent Adaptation}
\label{sec:supp_backbone_adaptation}

The magnitude of the source-token update varies across backbones.
Table~\ref{tab:supp_linear_prop} shows the largest relative change for
SigLIP-B, the smallest for DINOv2-B, with DINOv3-B in between. The qualitative
PCA visualizations show the same overall trend, with a more visible change
after refinement for SigLIP-B than for DINOv2-B. We therefore treat the amount
of source adaptation as backbone dependent rather than assuming a fixed
correction across representations.

\subsection{Effect of the Refiner in NAF}
\label{sec:supp_linear_prop}

In NAF, the attention weights are computed from the image, while the VFM
tokens are used as values. For a fixed image, changing the source tokens
therefore changes only the values being mixed. Let
\begin{equation}
    F_c' = R_\phi(F_c), \qquad
    \Delta F_c = F_c' - F_c .
\end{equation}
Then the change in the dense output is
\begin{equation}
    \Delta F_h
    =
    \mathrm{NAF}(I,F_c')
    -
    \mathrm{NAF}(I,F_c)
    =
    A(I)\Delta F_c ,
    \label{eq:supp_linear_prop}
\end{equation}
where $A(I)$ denotes the image-dependent mixing weights.

We check this relation on $100$ VOC~2012 validation images at $448^2$ using
the checkpoints from the main experiments. In practice,
$\mathrm{NAF}(I,\Delta F_c)$ matches the measured output change up to
numerical error.

\begin{table}[t]
\centering
\footnotesize
\setlength{\tabcolsep}{5pt}
\caption{\textbf{Effect of the refiner in NAF.}
Relative change of the source tokens and numerical error of
Eq.~\eqref{eq:supp_linear_prop}, averaged over $100$ VOC validation images
(mean~$\pm$~std).}
\label{tab:supp_linear_prop}
\begin{tabularx}{\columnwidth}{Xrr}
\toprule
Backbone & $\|\Delta F_c\| / \|F_c\|$ & Rel. error $\downarrow$ \\
\midrule
DINOv2-B & $0.24 \pm 0.02$ & $5.7\times10^{-4}$ \\
SigLIP-B & $0.78 \pm 0.07$ & $2.4\times10^{-4}$ \\
DINOv3-B & $0.51 \pm 0.03$ & $3.3\times10^{-4}$ \\
\bottomrule
\end{tabularx}
\end{table}

The refiner changes SigLIP-B features much more than DINOv2-B features,
with DINOv3-B in between. This agrees with the qualitative results in
Sec.~\ref{sec:supp_backbone_adaptation}, where SigLIP-B also shows a larger
change after refinement.

\section{Additional Cross-Backbone and Cross-Upsampler Results}
\label{sec:supp_transfer}

The main paper reports selected results across different backbones and
upsamplers. Table~\ref{tab:supp_cross_backbone} includes the remaining
settings evaluated with FRED. In each case, we keep the original upsampling
operator unchanged and train it together with the local refiner under the
FRED objective.

\begin{table}[t]
\centering
\scriptsize
\setlength{\tabcolsep}{2.8pt}
\renewcommand{\arraystretch}{1.15}
\caption{
\textbf{Additional cross-backbone and cross-upsampler results.}
Gains in parentheses are relative to the corresponding baseline.
}
\label{tab:supp_cross_backbone}
\begin{tabularx}{\columnwidth}{@{}Xrrr@{}}
\toprule
Setting
& VOC
& VOC$_{\mathrm{bnd}}$
& DAVIS \\
\midrule

DINOv2-B + NAF
& 86.37 & 71.35 & 73.60 \\
\rowcolor{fredbg}
\quad + FRED
& 87.26 \gain{+0.89}
& 74.88 \gain{+3.53}
& 74.80 \gain{+1.20} \\

\addlinespace[1pt]
DINOv2-B + AnyUp
& 85.55 & 70.29 & 70.90 \\
\rowcolor{fredbg}
\quad + FRED
& 86.94 \gain{+1.39}
& 75.04 \gain{+4.75}
& 72.98 \gain{+2.08} \\

\midrule
DINOv3-S+ + NAF
& 84.90 & 69.53 & 71.50 \\
\rowcolor{fredbg}
\quad + FRED
& 84.84 \gain{-0.06}
& 71.77 \gain{+2.24}
& 71.92 \gain{+0.42} \\

DINOv3-S+ + UPLiFT
& 84.72 & 66.16 & 70.20 \\
\rowcolor{fredbg}
\quad + FRED
& 85.39 \gain{+0.67}
& 73.11 \gain{+6.95}
& 72.60 \gain{+2.40} \\

\addlinespace[1pt]
DINOv3-B + NAF
& 87.79 & 73.13 & 72.10 \\
\rowcolor{fredbg}
\quad + FRED
& 87.70 \gain{-0.09}
& 75.12 \gain{+1.99}
& 73.72 \gain{+1.62} \\

DINOv3-B + UPLiFT
& 88.17 & 71.78 & 71.82 \\
\rowcolor{fredbg}
\quad + FRED
& 88.70 \gain{+0.53}
& 77.81 \gain{+6.03}
& 75.81 \gain{+3.99} \\

\addlinespace[1pt]
DINOv3-L + NAF
& 88.58 & 73.87 & 74.70 \\
\rowcolor{fredbg}
\quad + FRED
& 88.79 \gain{+0.21}
& 76.17 \gain{+2.30}
& 75.02 \gain{+0.32} \\

DINOv3-L + UPLiFT
& 88.61 & 71.31 & 73.34 \\
\rowcolor{fredbg}
\quad + FRED
& 89.62 \gain{+1.01}
& 78.92 \gain{+7.61}
& 76.75 \gain{+3.41} \\

\midrule
SigLIP-B + NAF
& 77.73 & 64.36 & 67.10 \\
\rowcolor{fredbg}
\quad + FRED
& 81.71 \gain{+3.98}
& 68.37 \gain{+4.01}
& 68.00 \gain{+0.90} \\

\bottomrule
\end{tabularx}
\end{table}

Across the ViT backbones, FRED improves both boundary accuracy and DAVIS
propagation for every upsampler. The DINOv3 results also allow us to compare
NAF and UPLiFT on the same backbones. FRED consistently improves boundary
accuracy for both, but the gains are larger with UPLiFT. On NAF, aggregate
VOC mIoU changes little while boundary mIoU improves by about two points;
UPLiFT shows larger gains in both boundary accuracy and DAVIS propagation.

One possible explanation is that the same geometric supervision interacts
differently with different upsampling architectures. Their receptive fields,
image encoders, and densification strategies differ: NAF derives spatial
mixing weights from pooled image features, whereas UPLiFT progressively
densifies features through recursive local updates. These differences may
affect how effectively the supervision is reflected in the final dense
representation, and therefore the attainable gain from FRED. Designing
upsamplers that better match the properties of DINOv3 is an interesting
direction for future work.

\section{Open-Vocabulary Segmentation}
\label{sec:supp_ov}

We evaluate the learned upsampling rule on open-vocabulary segmentation
using ProxyCLIP. In this protocol, the proxy backbone provides patch-level
spatial affinities, while CLIP ViT-L/14 provides the text-aligned feature
values used for classification. The upsampler is applied to these CLIP
features after proxy attention.

The local refiner is disabled in this experiment because it is trained in
the feature space of its source backbone and is not directly transferable
to the CLIP feature space. We therefore evaluate only the image-guided
upsampling rule learned during training. The results below should be viewed
as an evaluation of the learned upsampling kernel rather than the complete
FRED model.

\paragraph{Protocol.}
We follow the ProxyCLIP settings with $\beta=1.2$ and $\gamma=3.0$.
Inference uses $336\times336$ crops with stride $112$. Class embeddings are
obtained with the frozen CLIP text encoder using the standard 80-template
prompt ensemble. Pixel features and text embeddings are $\ell_2$ normalized
before cosine similarity. We use a logit scale of $40$, followed by softmax
and per-pixel argmax. For VOC, background synonyms are merged by taking the
maximum score before evaluation. The same protocol is used for all rows.

\begin{table}[t]
\centering
\scriptsize
\setlength{\tabcolsep}{2.2pt}
\renewcommand{\arraystretch}{1.15}
\caption{
\textbf{Open-vocabulary segmentation with ProxyCLIP.}
Unless otherwise noted, the proxy backbone and the backbone used to train the
upsampling kernel are the same. \textbf{FRED-trained} denotes an upsampler
trained under the FRED objective; the refiner is disabled for this evaluation.
Gains are relative to the corresponding NAF kernel.
}
\label{tab:supp_proxyclip}
\begin{tabularx}{\columnwidth}{@{}Xlrrr@{}}
\toprule
Backbone & Kernel & VOC21 & ADE20K & City \\
\midrule

DINOv2-S
& NAF
& 60.64 & 18.93 & 30.25 \\
\rowcolor{fredbg}
& FRED-trained
& 61.56 \gain{+0.92}
& 19.14 \gain{+0.21}
& 30.69 \gain{+0.44} \\

\addlinespace[1pt]
DINOv2-B
& NAF
& 59.77 & 19.08 & 30.27 \\
\rowcolor{fredbg}
& FRED-trained
& 60.82 \gain{+1.05}
& 19.37 \gain{+0.29}
& 31.04 \gain{+0.77} \\

\addlinespace[1pt]
DINOv3-S+
& NAF
& 60.33 & 19.26 & 31.54 \\
\rowcolor{fredbg}
& FRED-trained
& 60.60 \gain{+0.27}
& 19.28 \gain{+0.02}
& 31.02 \gain{-0.52} \\

\addlinespace[1pt]
DINOv3-B
& NAF
& 61.62 & 19.76 & 32.45 \\
\rowcolor{fredbg}
& FRED-trained
& 61.96 \gain{+0.34}
& 19.82 \gain{+0.06}
& 32.13 \gain{-0.32} \\

\addlinespace[1pt]
SigLIP-B
& NAF
& 50.22 & 16.41 & 24.63 \\
\rowcolor{fredbg}
& FRED-trained
& 49.87 \gain{-0.35}
& 16.19 \gain{-0.22}
& 23.03 \gain{-1.60} \\

\addlinespace[1pt]
CLIP-L
& NAF
& 47.98 & 15.53 & 20.59 \\
\rowcolor{fredbg}
& FRED-trained
& 50.19 \gain{+2.21}
& 16.46 \gain{+0.93}
& 23.03 \gain{+2.44} \\

\bottomrule
\end{tabularx}
\end{table}

\paragraph{CLIP-trained kernel.}
The CLIP-L rows avoid cross-backbone kernel transfer because the upsampling
kernel is trained on CLIP visual features and later applied to CLIP values
after the ProxyCLIP attention stage. The latter still changes the feature
distribution seen by the upsampler, so this is not a strictly matched-feature
evaluation. Training with FRED improves all three datasets, from
$47.98$ to $50.19$ on VOC21, $15.53$ to $16.46$ on ADE20K, and $20.59$ to
$23.03$ on Cityscapes.

\paragraph{Transfer across feature spaces.}
The other rows test a harder setting in which the kernel is learned with a
different backbone and then applied to CLIP values. The DINOv2 kernels improve
consistently on all three datasets. DINOv3 also improves on VOC21 and ADE20K,
while Cityscapes changes little or decreases slightly. In contrast, the
SigLIP-trained kernel does not transfer as well. Since the final feature space
and text classifier are fixed to CLIP in all rows, these results mainly
measure how well the learned upsampling rule transfers across feature spaces.
\section{Additional Qualitative Results}
\label{sec:supp_qual}
\begin{figure}[t]
    \centering
    \includegraphics[width=\columnwidth]{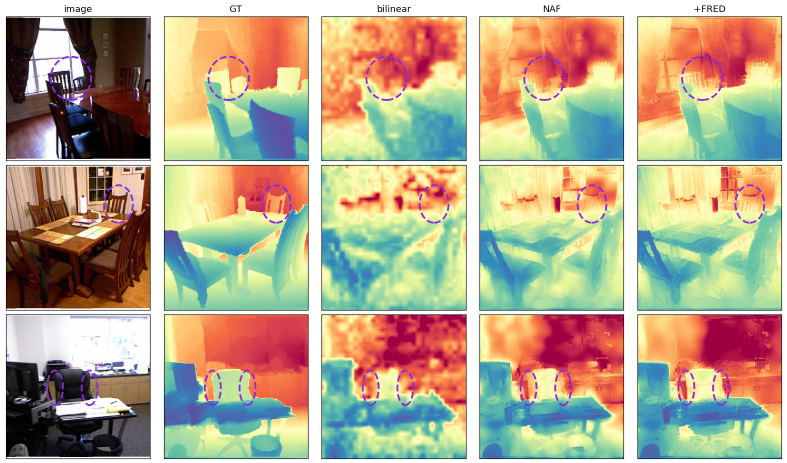}
    \caption{
    \textbf{Qualitative depth estimation results.}
    From left to right: input image, ground truth, bilinear upsampling,
    NAF, and NAF+FRED. Dashed circles highlight regions with noticeable
    differences in local structure and object boundaries.
    }
    \label{fig:qual_depth}
\end{figure}
\begin{figure}[t]
    \centering
    \includegraphics[width=\columnwidth]{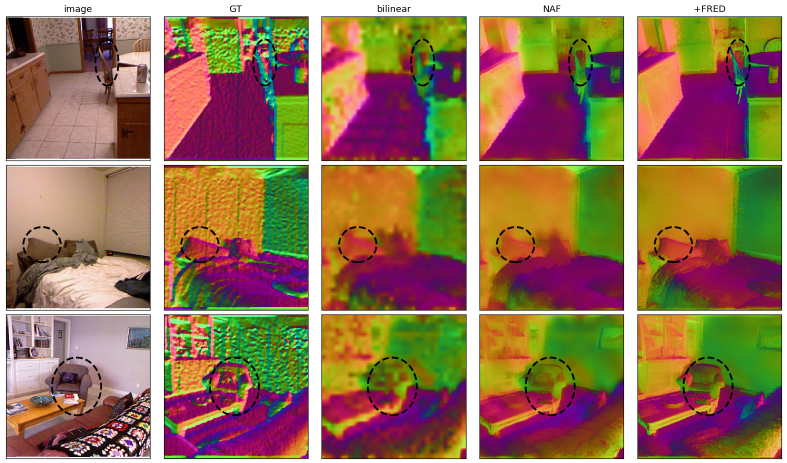}
    \caption{
    \textbf{Qualitative surface-normal prediction results.}
    From left to right: input image, ground truth, bilinear upsampling,
    NAF, and NAF+FRED. 
    }
    \label{fig:qual_normal}
\end{figure}
\begin{figure}[t]
    \centering
    \includegraphics[width=\columnwidth]{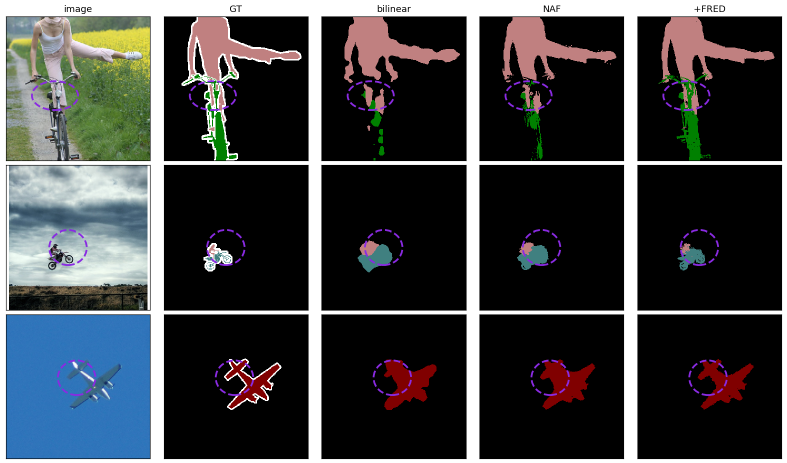}
    \caption{
    \textbf{Qualitative semantic segmentation results.}
    From left to right: input image, ground truth, bilinear upsampling,
    NAF, and NAF+FRED. 
    }
    \label{fig:qual_seg}
\end{figure}
\subsection{Qualitative Results on Dense Prediction Tasks}
\label{sec:supp_qual_dense}

Figures~\ref{fig:qual_depth}--\ref{fig:qual_seg} show additional examples on
depth estimation, surface-normal prediction, and semantic segmentation.
The highlighted regions focus on locations where the coarse feature grid
leaves local structure ambiguous.
For depth estimation (Fig.~\ref{fig:qual_depth}), FRED gives cleaner transitions around furniture and other
foreground objects, without introducing the high-frequency artifacts visible
in the bilinear result.
For surface normals
(Fig.~\ref{fig:qual_normal}), FRED preserves sharper changes around object boundaries. The difference is most
visible around small objects and furniture.

For semantic segmentation (Fig.~\ref{fig:qual_seg}), the improvement is
mainly on thin structures and small objects. FRED better preserves narrow
parts and object boundaries that are partially removed or merged by bilinear
upsampling and NAF. These examples are consistent with the quantitative
results, where FRED gives larger gains on boundary-sensitive metrics than on overall region accuracy.

\subsection{DAVIS Propagation Examples}
\label{sec:supp_davis_qual}

\begin{figure*}[t]
    \centering
    \includegraphics[width=\textwidth]{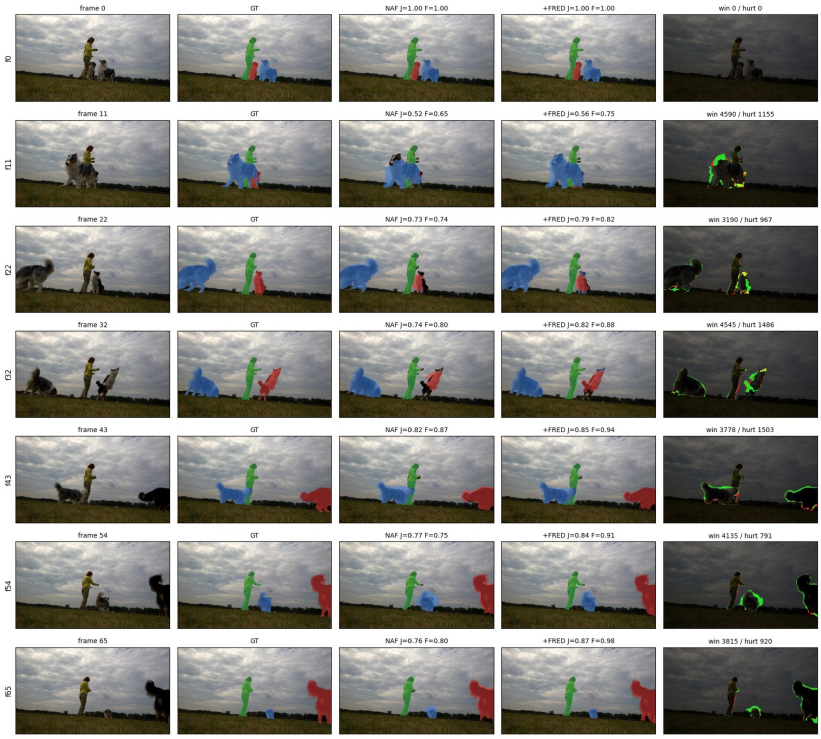}
    \caption{
    \textbf{DAVIS propagation example on \emph{dogs-jump}.}
    Each row shows a frame from the sequence, the ground-truth mask,
    propagation with zero-shot NAF, propagation with FRED, and their
    disagreement. The difference becomes more visible in later frames,
    particularly around moving object boundaries.
    }
    \label{fig:davis_dogs_jump}
\end{figure*}

Figure~\ref{fig:davis_dogs_jump} shows an example from DAVIS, where we compare
zero-shot NAF with the full FRED model. The difference is relatively small
early in the sequence, but becomes more visible in later frames as the object
appearance and pose change.
For \emph{dogs-jump}, the average J\&F gain increases from $+2.7$ over the
first third of the video to $+12.0$ over the last third.

We observe similar late-frame improvements on \emph{dog},
\emph{motocross-jump}, and \emph{libby}. This is consistent with the DAVIS
results in the main paper, where FRED improves correspondence-based mask
propagation.

\section{Efficiency and Complexity}
\label{sec:supp_efficiency}

All geometry-specific components are discarded after training. The deployed
model consists only of the local refiner and the original upsampler. Since the
refiner runs at the source-token grid rather than the dense output grid, its
inference overhead is small. Under the main-paper measurement protocol on a single RTX A6000 at batch size
$1$ in fp32, upsampling a $32^2$ token grid to a $448^2$ dense feature field takes $67.0$\,ms and $1.8$\,GB for FRED, compared with $65.9$\,ms and
$1.8$\,GB for the unmodified upsampler. The refiner therefore adds roughly
one millisecond in this setting. Timings use a single RTX A6000 in fp32 at batch size $1$ (PyTorch 2.4,
CUDA 11.8), with $8$ warmup iterations followed by $30$ timed iterations and
CUDA synchronization before and after timing. UPLiFT is the released
DINOv2-S variant; AnyUp is the public release.

\begin{table}[t]
\centering
\footnotesize
\setlength{\tabcolsep}{4pt}
\caption{\textbf{Inference efficiency.} All methods are measured with the
same hardware, batch size, precision, warmup, and timing protocol.}
\label{tab:supp_efficiency}
\begin{tabularx}{\columnwidth}{Xrrr}
\toprule
Method & Params & Time (ms) & Memory (GB) \\
\midrule
NAF & 0.66M & 65.9 & 1.8 \\
NAF + FRED & 2.64M & 67.0 & 1.8 \\
UPLiFT & 0.79M & 75.0 & 9.1 \\
AnyUp & 0.88M & 161.5 & 7.9 \\
\bottomrule
\end{tabularx}
\end{table}

\section{Additional Discussion}
\label{sec:supp_discussion}

A central question in dense feature upsampling is how to supervise locations
where the backbone does not provide a direct feature observation. A simple
choice is to construct a dense target by interpolating the observed features
and regress the upsampled representation toward it. Our results show that this
choice is not neutral: even when the interpolated target is augmented with the
same geometric information used by FRED, the resulting representation remains
smoother and leads to weaker performance in video propagation.

FRED instead keeps the directly observed VFM features as anchors and uses
geometry to constrain the unresolved locations without assigning them fixed
feature vectors. The dense-regression controls support this distinction.
Geometry and BAR improve dense regression, but they do not remove the
smoothing introduced by regressing interpolated feature targets. This is the
main motivation behind our formulation: preserve feature values where they
are observed, and supervise structure where they are not.

This view is useful beyond the specific backbones studied here. Many
foundation models are trained primarily for semantic, language-aligned, or
domain-specific objectives rather than dense geometric prediction. Their
coarse features may contain strong semantics while still lacking the spatial
organization needed by dense tasks. More generally, supervising unresolved
locations through task-relevant structural cues, rather than fixed dense
feature targets, provides a way to improve dense structure while keeping the
backbone frozen. This may be useful for vision-language models, where semantic
alignment should be preserved, and for domain-specific foundation models such
as those used in medical imaging, where the appropriate structural cues may
differ from depth and normals and retraining the backbone can be expensive.

\end{document}